\documentclass[10pt,twocolumn,letterpaper]{article}

\usepackage[pagenumbers]{wacv}

\usepackage{amsmath}
\usepackage{graphicx}
\ifdefined\SkipCutedPackage\else
  \usepackage{cuted}
\fi
\usepackage{caption}
\usepackage{subcaption}
\usepackage{multirow}
\usepackage{booktabs}

\usepackage{iftex}
\ifPDFTeX
  \usepackage[accsupp]{axessibility}
\fi

\definecolor{myborder}{RGB}{219,219,219}

\definecolor{keepredcolor}{RGB}{220,38,38}      
\definecolor{errororangecolor}{RGB}{245,158,11}

\definecolor{keeppinkcolor}{RGB}{255,105,180} 
\definecolor{keeporangecolor}{RGB}{255,192,0} 
\definecolor{keeppurplecolor}{RGB}{128,0,128} 
\definecolor{keepgraycolor}{RGB}{100,100,100}

\newcommand{\keepred}[1]{\textcolor{keepredcolor}{#1}}
\newcommand{\errororange}[1]{\textcolor{errororangecolor}{#1}}

\newcommand{\keeppink}[1]{\textcolor{keeppinkcolor}{#1}}
\newcommand{\keeporange}[1]{\textcolor{keeporangecolor}{#1}}
\newcommand{\keeppurple}[1]{\textcolor{keeppurplecolor}{#1}}

\definecolor{wacvblue}{rgb}{0.21,0.49,0.74}
\usepackage{xcolor}
\usepackage[pagebackref,breaklinks,colorlinks,allcolors=wacvblue]{hyperref}

\def\wacvPaperID{1375} \def\confName{WACV}
\def\confYear{2027}

\title{Post-Hoc Domain-Specific Subject Refinement for \\ Generated Commercial Imagery}

\author{
Qiqi Gao \qquad Jiafeng Mao \qquad Xingchao Yang\\
AI Lab, CyberAgent\\
{\tt\small \{gao\_qiqi,jiafeng\_mao,you\_koutyo\}@cyberagent.co.jp}
}

\begin{document}
\maketitle

\begin{strip}
    \vspace*{-2mm}
    \includegraphics[width=0.99\linewidth]{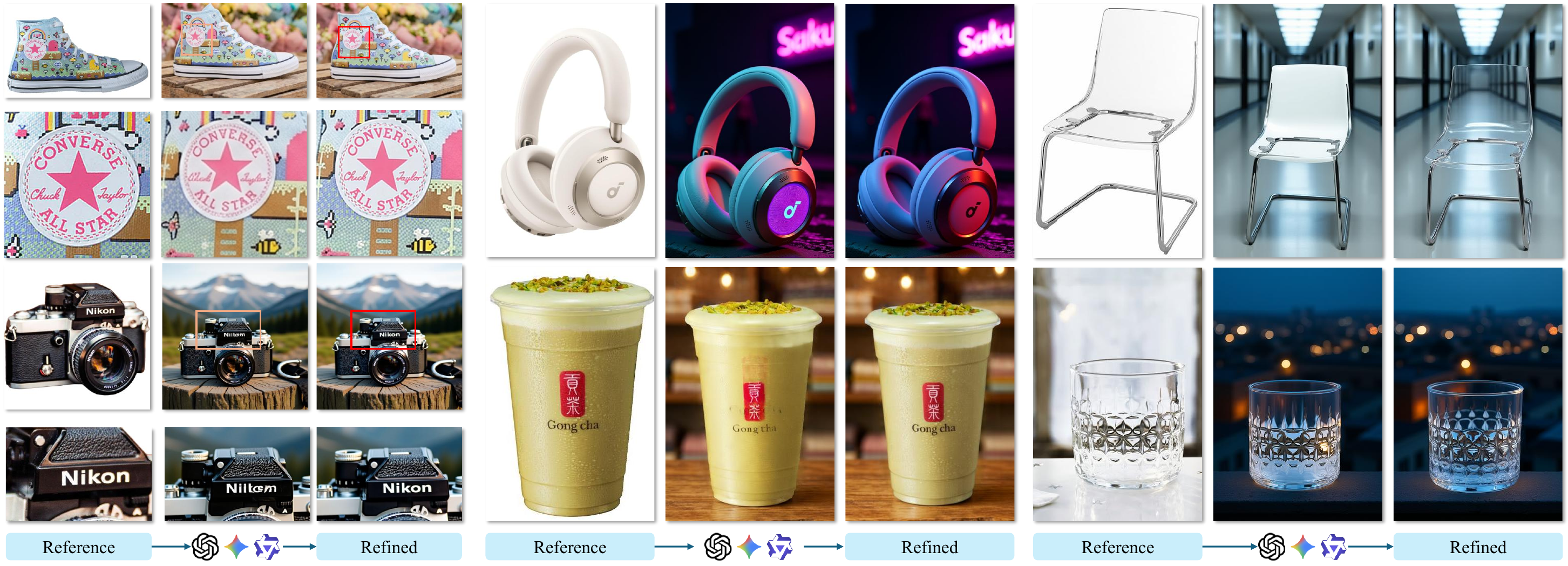}
    \captionsetup{hypcap=false}
    \captionof{figure}{Use cases of our refiner for refining generative content created from brand assets. Our method is effective in challenging scenarios such as logo/text restoration and transparent-object appearance correction. \keepred{Red boxes} indicate correctly restored regions, while \errororange{orange boxes} denote areas where the generated image deviates from the reference.}
    \label{fig:teaser}
\end{strip}

\begin{abstract}
Subject-driven image generation is a core need in commercial production. While recent image generation and editing models can produce realistic commercial imagery, their outputs are often unusable in practice due to inconsistent fine-grained subject details such as logos, text, and materials. We therefore treat subject correction as a problem in its own right. Given a generated image with acceptable layout, pose, and background, we refine only the subject-specific errors, guided by a reference. We argue that what matters is not architecture but supervision data: what a model should correct and preserve can be shaped directly through how its training data is built. We propose a reusable triplet data construction paradigm that organizes heterogeneous sources into a unified supervision format. This formulation enables a lightweight post-hoc refiner to learn both reference-guided subject correction and preservation of accepted scene content. We instantiate the refiner using an existing OminiControl/FLUX.1-dev backbone with LoRA, without task-specific modules, auxiliary losses, or inference-time spatial guidance. Experiments on controlled test cases and real upstream-generator failures show that domain-aligned triplet supervision yields the best foreground correction while keeping background drift comparable to mask-restricted methods, across product appearance, transparent objects, and illumination mismatch.
\end{abstract}

\section{Introduction}
\label{sec:intro}

Subject-driven image generation places a specific subject, such as a product or brand asset, into a target scene while preserving its identity, and is now a core component of commercial content production. This is increasingly done with recent general-purpose multimodal generation and editing models ~\cite{saharia2022imagen,ramesh2021zeroshot,openai2023gpt4,geminiteam2023gemini}, which produce results with reasonable layout and convincing global appearance. In real commercial pipelines, however, these results are often not directly usable. An image may look correct overall yet contain critical subject-level errors, such as distorted logos, garbled packaging text, shifted color, or incorrect reflections in transparent objects. For consumer-facing content, a single error can render the entire image unusable, forcing manual rework or full regeneration in production pipelines. We therefore focus on a last-mile refinement setting: given an image whose layout, pose, and background are already acceptable, the goal is to correct the residual subject errors using a reference image, rather than regenerate or semantically transform the whole image.

We treat this correction as a stage decoupled from generation. Synthesizing a flawless image from scratch is highly under-constrained, whereas correcting the subject details in an already acceptable image is a far more constrained and tractable sub-problem, since most degrees of freedom are already fixed by the input. In this setting, the model must establish correspondence between the input and the reference. Since existing multi-image conditional backbones naturally support such cross-image interaction through the attention mechanism~\cite{bahdanau2015neural}, what is missing is supervision that tells the model which details to correct and which to preserve. The bottleneck is not a new alignment architecture, but data.

Our central contribution is a reusable, domain-specific data construction paradigm. We shape correction behavior through the composition of the data rather than through model design. Our supervision unit is a triplet consisting of an input image to be corrected, a reference that provides appearance cues, and a target that defines the corrected result while preserving the surrounding scene. Such triplets are rarely available off the shelf, and different sources are missing different components. The unifying principle we propose is to convert heterogeneous sources into the same three roles, regardless of which components are initially available. From a single clean target, we synthesize both the input and the reference. From paired data, we generate the one remaining role. For the most challenging domains, where no usable source exists, we capture and build the triplet from scratch. This paradigm brings diverse sources, including generic objects, product and brand assets, transparent objects, and real captures under varied illumination, into a single supervision format. Targeting a new domain then requires only domain-appropriate data in the same three roles, with no architectural change. This makes the approach a practical fit for production pipelines.

Our contributions are summarized as follows:
\begin{itemize}
\item We show that background-preserving reference-based subject refinement can be approached as a data-centric adaptation problem: with an existing conditioning backbone and no task-specific modules, auxiliary losses, or inference-time spatial guidance, correction behavior is driven entirely by the composition of the training triplets.

\item We propose a scalable domain-specific triplet construction paradigm, expressed as an explicit completion rule based on which components a source initially provides (target only / paired / none), so that targeting a new domain reduces to organizing domain-appropriate images into the same three roles rather than changing the model.

\item We apply this paradigm across practical refinement domains, including product/brand imagery, transparent objects, and illumination mismatch, and evaluate the resulting refiner on controlled test cases and real upstream-generator failures, showing that a zero-guidance, architecture-unchanged refiner improves foreground correction while maintaining background stability comparable to mask-restricted methods.
\end{itemize}

\section{Related Work}
\subsection{Subject-driven Image Synthesis}
Subject-driven image synthesis aims to integrate a reference subject into a prompt-specified scene while faithfully preserving its identity. Early methods achieve strong subject fidelity through per-subject fine-tuning~\cite{gal2023,ruiz2023,KumariZ0SZ23}. Later methods improve efficiency using additional image encoders~\cite{ye2023ipadapter, Li2023,eliteiccv2023, Shi_2024_CVPR, instanceidarxiv2024} or transformer-based multi-image conditioning mechanisms~\cite{zhou2024,lhhuang2024iclora,tan2025,Wu2025, dreamosa2025, freecusiccv2025}. However, these methods still struggle to preserve fine-grained subject details.

Recent large multimodal foundation models~\cite{openai2023gpt4,geminiteam2023gemini,qwenimageedit2511} and multimodal generators~\cite{Xiao2025,Wu2026} enable instruction- and example-guided editing, yet often trade off identity, text alignment, and locality, causing drift or loss of fine details. We instead correct subtle subject errors in generated images while preserving non-subject content.
\subsection{Image Editing}
Text-driven image editing frameworks enable users to modify specific visual elements using only prompts, operating through either instruction-following~\cite{brooks2023, Zhang2023MagicBrush,brushneteccv2024} or inversion-based mechanisms~\cite{brack2024ledits,rout2025rfinversion}. While flexible, these methods often lack instance-specific, fine-grained control.

Reference-based editing operates at either global or localized granularity. Global editing methods, whether mask-based~\cite{yang2023paintbyexample, Song2024, li2023dreamedit, freecomposeeccv2024, Chen_2024_CVPR,song2026} or mask-free~\cite{he2026freeedit}, typically target subject replacement or composition rather than subtle appearance correction.
MimicBrush~\cite{chen2024zeroshot} enables imitative localized edits but relies strictly on user-provided editing masks to restrict feature propagation. In contrast, our mask-free refiner corrects fine-grained subject details conditioned on a reference while preserving pose and composition.

\subsection{Post-hoc Refinement}
A few very recent works~\cite{Jun2026,Ouyang2026} study post-hoc refinement of generated images. They are closely related to ours in that they also train reference-guided post-editing models using reference-degraded-target triplets. These works place particular emphasis on text and logo restoration, as reflected in their data construction and evaluation examples.
FlowFixer~\cite{Jun2026} proposes a data curation pipeline based on one-step denoising and introduces a ground-truth-free evaluation metric based on keypoint matching. ImageCritic~\cite{Ouyang2026} focuses on model-side mechanisms for correcting fine-grained inconsistencies, introducing attention alignment, a detail encoder, and an agent chain for local patch refinement.

Our work differs in two ways. First, where the contribution lies: FlowFixer and ImageCritic improve model-side or pipeline-side mechanisms (denoising curation, attention alignment, detail encoders, agent-based patch refinement), whereas we leave the architecture unchanged and study how to complete triplet supervision when components are missing. Second, in domain coverage: both works mainly target text and logo restoration, while our paradigm extends to transparent objects and illumination mismatch. We view our data-centric formulation as complementary to these model-side efforts.

\section{Method}
\label{sec:method}

\subsection{Task Formulation}
\label{sec:task_formulation}

Given an initial generated image \(I_{\text{in}} \in \mathbb{R}^{H \times W \times 3}\) and a reference image \(I_{\text{ref}}\) of the same subject, our goal is to predict a refined image
\[
I_{\text{out}} = \mathcal{F}_{\theta}(I_{\text{in}}, I_{\text{ref}}).
\]
Here, the subject appears in the foreground, and its visual identity
or appearance should be consistent with the reference. The reference image may differ from the input in viewpoint, pose, illumination, scale, or background, and is not assumed to be spatially aligned with \(I_{\text{in}}\).

The desired output should satisfy three properties. First, \(I_{\text{out}}\) should match the subject appearance specified by \(I_{\text{ref}}\) better than \(I_{\text{in}}\) does, including local texture, material, color, text/logo details, geometry, and transparent-object appearance. Second, it should preserve the accepted scene content of \(I_{\text{in}}\), especially non-subject regions. Third, it should retain the global layout, viewpoint, and subject pose of \(I_{\text{in}}\).

At inference time, the refiner needs only \(I_{\text{in}}\) and \(I_{\text{ref}}\),  with no access to the upstream generator, foreground masks, or ground-truth targets and without per-instance optimization. It therefore plugs in as a post-hoc module after any existing generation or editing system. 

\subsection{Domain-Specific Triplet Supervision}
We view post-hoc subject refinement as a data-centric problem: given an existing generative backbone with sufficient conditioning capability, the key challenge is to provide supervision that specifies both what should be corrected and what should be preserved. Rather than relying on task-specific architectural changes or auxiliary losses, we train the refiner from domain-specific triplets that encode the desired correction and preservation behavior.

Each training sample follows the triplet format
\[
(I_{\text{in}}, I_{\text{ref}}, I_{\text{target}}),
\]
where \(I_{\text{target}}\) is a clean image of a target subject in a scene, \(I_{\text{in}}\) is a degraded variant in which the target subject is corrupted either locally or entirely, and \(I_{\text{ref}}\) is another image of the same subject that provides the desired appearance cues. The degradation in \(I_{\text{in}}\) should primarily affect the target subject, while the non-subject content should remain close to \(I_{\text{target}}\). In contrast, \(I_{\text{ref}}\) is not required to share the same viewpoint, pose, illumination, or background as \(I_{\text{target}}\).

The primary difficulty is that such triplets are rarely available directly from public datasets. Recent work has recognized the usefulness of this supervision format. ImageCritic~\cite{Ouyang2026} constructs reference-degraded-target triplets via VLM-based selection and explicit degradation to simulate common artifacts such as logo misalignment and text generation errors in generated images. In this work, we focus on a complementary question: how to construct domain-specific triplets when one or more components are missing, and how to adapt the same refinement workflow to different application domains and failure modes.

\paragraph{A completion rule based on available components.}
The central principle is to convert each source into the same three roles---$I_{\text{in}}$ specifies the failure to correct, $I_{\text{ref}}$ specifies the desired subject appearance, and $I_{\text{target}}$ specifies the corrected result while preserving the surrounding scene---and to \emph{complete whichever roles are missing} according to a small, source-agnostic decision rule:

\begin{enumerate}
    \item \textbf{Target only.} If a source provides only a clean image, treat it as $I_{\text{target}}$ and synthesize the other two: derive $I_{\text{in}}$ by degrading the target subject (globally or locally), and derive $I_{\text{ref}}$ by applying randomized geometric transformations to the target foreground.
    \item \textbf{Paired.} If a source already provides two of the three roles (e.g., a target--reference pair or a target--degraded pair), keep those two and synthesize only the single missing role using the degradation or transformation operators mentioned above.
    \item \textbf{No usable source.} If no public source captures the domain's failure mode (e.g., transparent-object optics or illumination mismatch), construct the triplet from scratch through targeted generation or controlled capture.
\end{enumerate}

This rule is what makes the paradigm reusable: adapting to a new application domain requires only collecting domain-appropriate images and following the same rules, with no change to the model. The instantiation below applies this rule to six complementary sources (Table~\ref{tab:source_summary}), chosen to cover generic objects, product imagery, transparent objects, and illumination mismatch. The sources themselves are not part of the paradigm and can be replaced.
 
These six sources differ in what information is initially available, and we organize the construction according to these availability patterns (the three cases above) rather than by dataset identity, since the same triplet roles are shared across sources.

\begin{table}[t]
\centering
\small
\captionsetup{skip=4pt} \caption{Data sources used for domain-specific triplet construction. The table summarizes whether the source is real data, the refinement domain, and the number of unique triplets.}
\label{tab:source_summary}
\resizebox{1.0\linewidth}{!}{
\begin{tabular}{l c p{6.2cm} r}
\toprule
Data source & Real? & Refinement domain & \#Triplets \\
\midrule
OpenImages~\cite{OpenImages2}
& Yes
& Generic objects; local subject-detail refinement
& 14,235 \\

UniREdit-Data-100K~\cite{han2026}
& No
& Subject material and appearance modification (1579); local subject-detail refinement (4345)
& 5,924 \\

SynCamVideo~\cite{bai2025}
& No
& Refinement based on references with viewpoint gaps
& 2,432 \\

Proprietary brand assets
& No
& Commercial product refinement, including logos, packaging, color, and material appearance
& 3,572 \\

Generative models~\cite{flux2024, nanobananapro} & No
& Transparent objects & 197 \\

In-house camera captures
& Yes
& Transparent objects and illumination mismatch
& 3,675 \\
\bottomrule
\end{tabular}
}
\end{table}

\noindent\textbf{Case 1 --- Building triplets from a single target image.}
The most common case is that only a clean target image is available, as in OpenImages~\cite{OpenImages2} or proprietary brand assets collections. Given a target image \(I_{\text{target}}\), we synthesize both the degraded input \(I_{\text{in}}\) and the reference image \(I_{\text{ref}}\). 

\begin{figure}[htb]
  \centering
  \captionsetup{skip=4pt} \setlength{\tabcolsep}{0pt}
  \begin{tabular}{@{}c@{}c@{}c@{}c@{}c@{}}
    {\scriptsize Target} &
    {\scriptsize Color Shift} &
    {\scriptsize \shortstack{Gaussian\\Blur}} &
    {\scriptsize \shortstack{Geometric\\Distortion}} &
    {\scriptsize \shortstack{Additive\\Noise}} \\[2pt]

    \includegraphics[width=0.20\columnwidth]{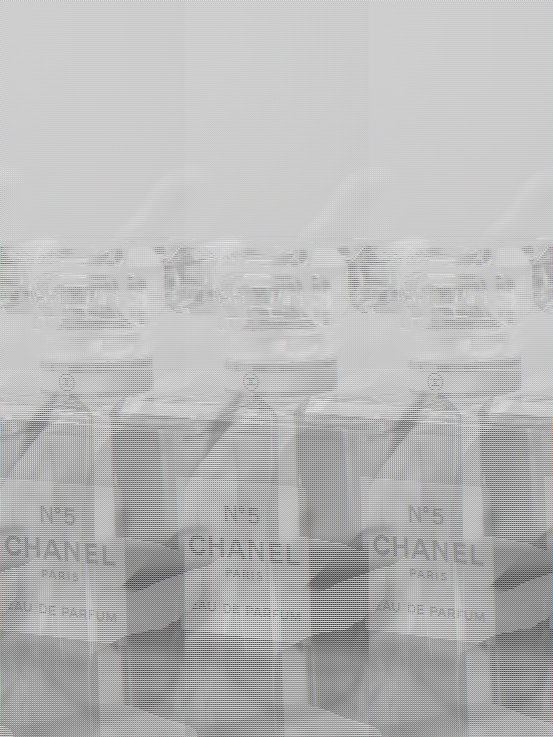} &
    \includegraphics[width=0.20\columnwidth]{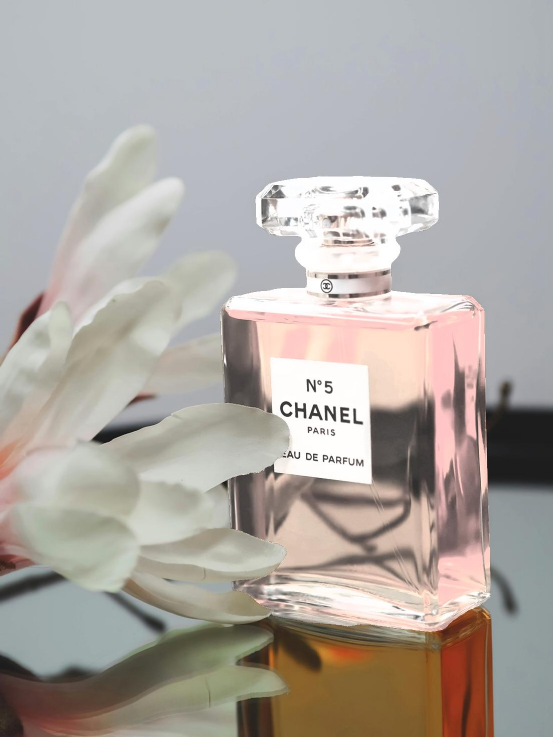} &
    \includegraphics[width=0.20\columnwidth]{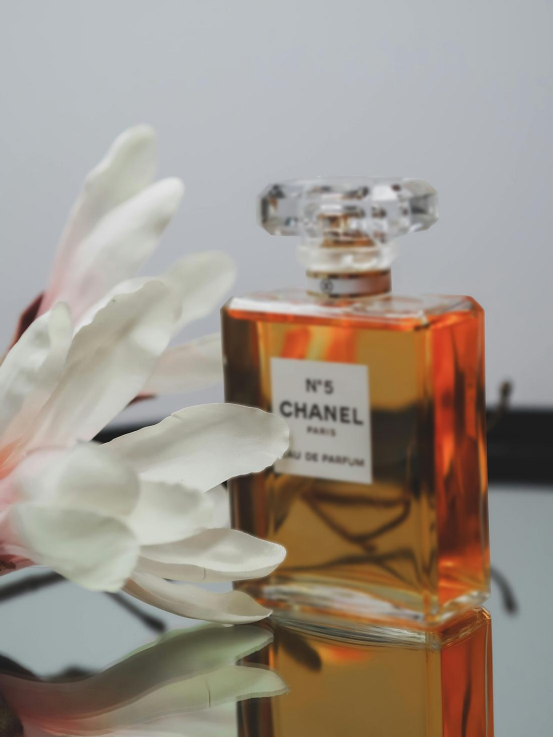} &
    \includegraphics[width=0.20\columnwidth]{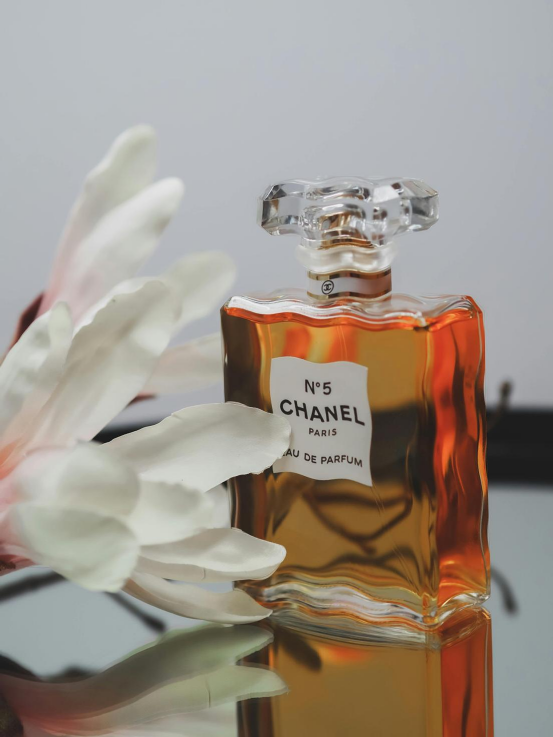} &
    \includegraphics[width=0.20\columnwidth]{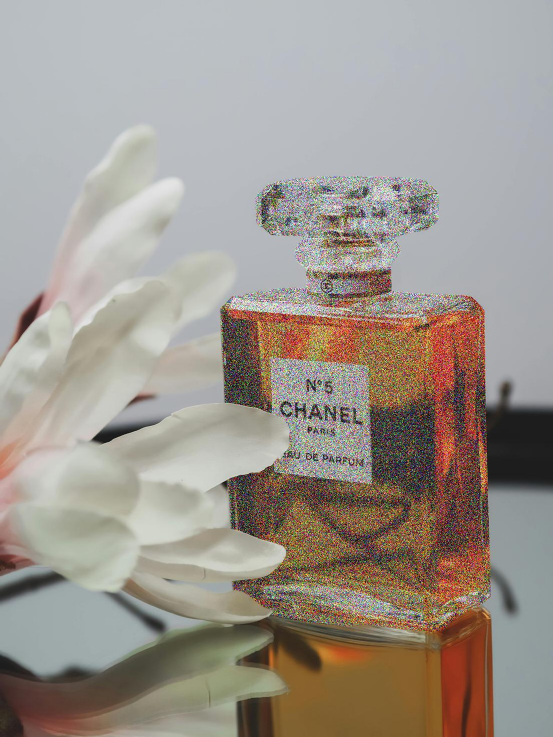} \\
  \end{tabular}
  \caption{\textbf{Randomized subject perturbations.} We apply color shift, additive noise, geometric distortion, and Gaussian blur to the entire foreground subject and composite it back using a foreground mask. 
  Shown on a public Pexels image for illustration (not training data).}
  \label{fig:degradation}
\end{figure}

\begin{figure}[htb]
\centering
\captionsetup{skip=4pt} \setlength{\tabcolsep}{0pt}
\begin{tabular}{@{}c@{\hspace{-0.8pt}}c@{\hspace{-0.8pt}}c@{\hspace{-0.8pt}}c@{\hspace{-0.8pt}}c@{}}
{\scriptsize Target} &
{\scriptsize \shortstack{Foreground\\Mask}} &
{\scriptsize \shortstack{Inpaint\\Mask}} &
{\scriptsize Degraded} &
{\scriptsize Reference} \\[2pt]

\includegraphics[width=0.198\columnwidth,clip,trim=3pt 3pt 3pt 3pt]{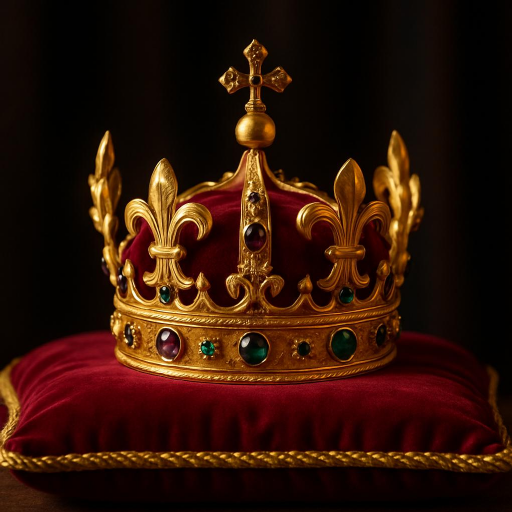} &
\includegraphics[width=0.198\columnwidth,clip,trim=3pt 3pt 3pt 3pt]{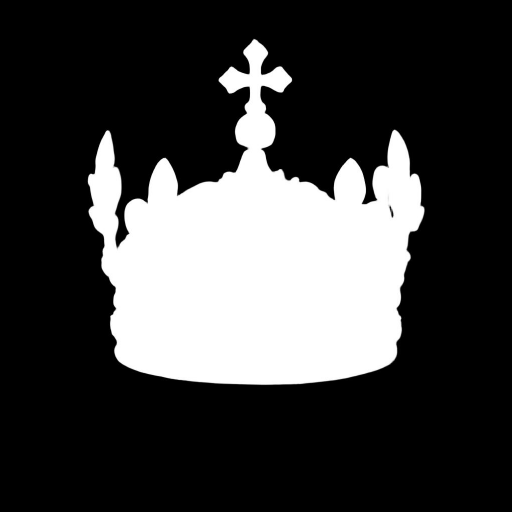} &
\includegraphics[width=0.198\columnwidth,clip,trim=3pt 3pt 3pt 3pt]{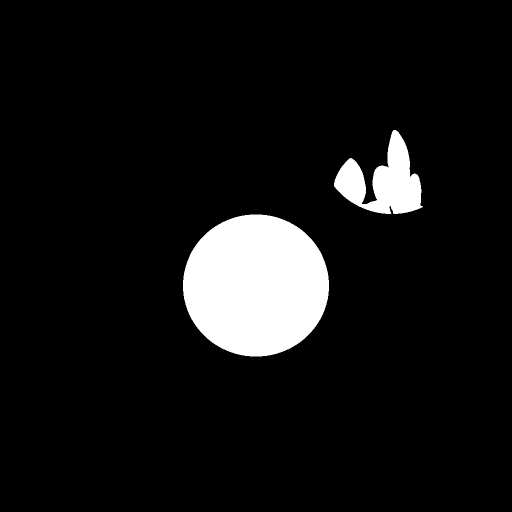} &
\includegraphics[width=0.198\columnwidth,clip,trim=3pt 3pt 3pt 3pt]{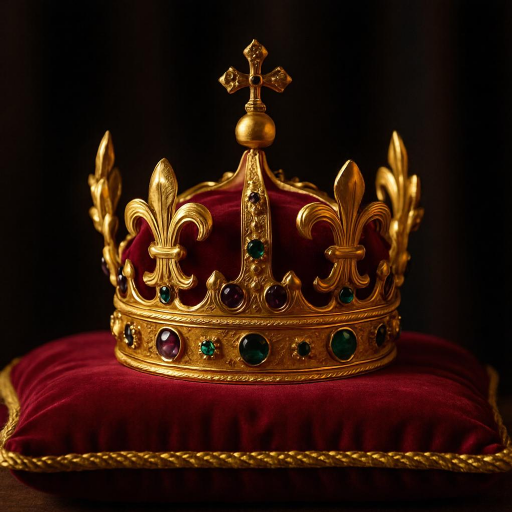} &
\setlength{\fboxrule}{0.3pt}\fcolorbox{myborder}{white}{\includegraphics[width=0.19\columnwidth,clip,trim=3pt 3pt 3pt 3pt]{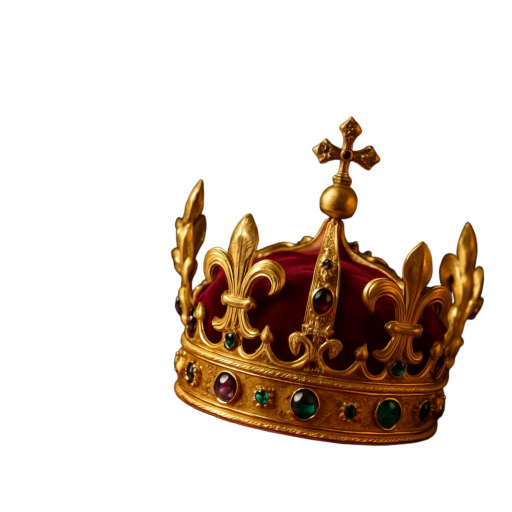}} \\
\end{tabular}
\caption{\textbf{Inpainting-based local degradation.} 
We inpaint detail-rich regions within the foreground mask using FLUX.1-Fill-dev. The reference is created by applying randomized geometric transformations to the foreground.} \label{fig:variant}
\end{figure}

To construct \(I_{\text{in}}\), we define two complementary types of degradation. 
The first, subject degradation, perturbs the entire foreground subject (Fig.~\ref{fig:degradation}): we apply a randomly selected perturbation—color shift, additive noise, geometric distortion, or Gaussian blur—and composite it back using a foreground mask, corrupting the subject while preserving the background and layout. The second, local degradation, corrupts only localized details (Fig.~\ref{fig:variant}): we identify detail-rich regions in the foreground, mask them, and inpaint with FLUX.1-Fill-dev~\cite{flux2024}. This matches the last-mile setting, where the image is globally acceptable but contains localized subject errors. Mixing these two types encourages different aspects of refinement. 

For \(I_{\text{ref}}\), we apply randomized geometric transformations (translation, scaling, flipping, mild rotation, and perspective/shearing) to the foreground of \(I_{\text{target}}\). This preserves identity while introducing spatial variation, so the triplet forces the model to use the reference for appearance guidance rather than pixel-aligned copying.

\noindent\textbf{Case 2 --- Building triplets from paired data.}
Some sources provide partial triplets, such as target-reference or target-degraded pairs. We complete the missing component using source-appropriate construction procedures.

For sources that provide target-reference pairs, such as SynCamVideo~\cite{bai2025}, we extract paired frames from two synchronized camera renders of the same subject at the same timestep. One camera view is used as \(I_{\text{target}}\), while the other view is used as \(I_{\text{ref}}\), after lightweight geometric transformations. Since the two views depict the same subject under different viewpoints, they provide naturally non-aligned references. The degraded input \(I_{\text{in}}\) is then generated from \(I_{\text{target}}\) using the local degradation procedure described above. 

For sources that provide target-degraded pairs, such as the material-modification subset of UniREdit-Data-100K~\cite{han2026}, we use the edited image as \(I_{\text{in}}\) and the original image as \(I_{\text{target}}\). These pairs provide subject material or appearance changes, although the background may not be perfectly invariant. We treat such residual background changes as noisy supervision. Since a separate reference image is not provided, we synthesize \(I_{\text{ref}}\) by applying randomized geometric transformations described above to the foreground subject of \(I_{\text{target}}\).

\noindent\textbf{Case 3 --- Building triplets from scratch.} 
For domains where public datasets are insufficient, we build complete triplets from scratch. Transparent products, such as perfume bottles, are common subjects in commercial imagery. In addition, products are often placed in scenes with diverse lighting conditions to create aesthetically pleasing content. Refining such images is particularly challenging. 

\begin{figure}[h]
  \captionsetup{skip=4pt} \includegraphics[width=\linewidth]{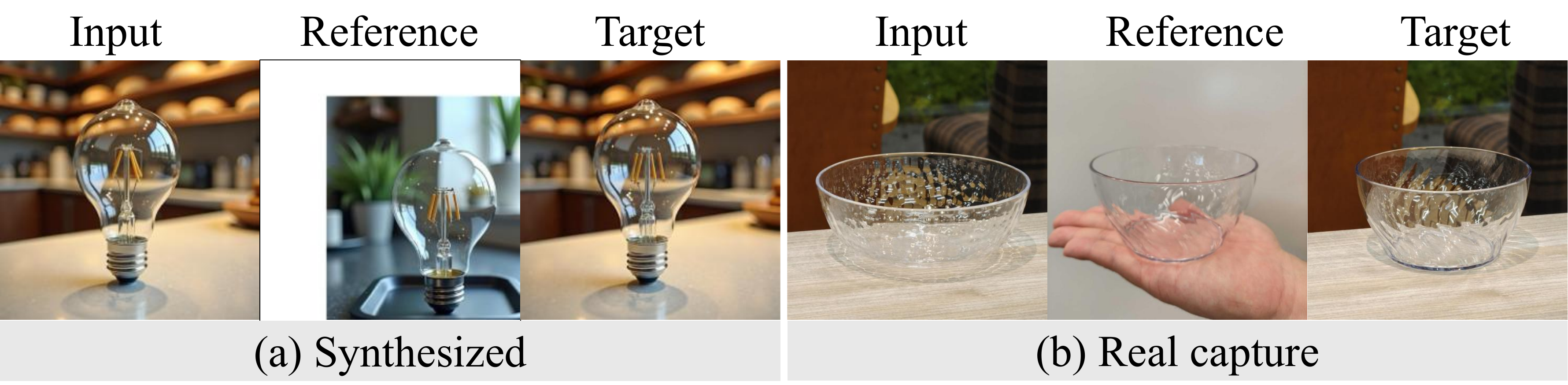}
    \caption{\textbf{Data triplets for transparent objects.} 
    (a) Synthesized: $(I_{\text{in}}, I_{\text{ref}})$ pairs from FLUX.1-dev with manually retained inconsistencies; $I_{\text{target}}$ by Nano Banana Pro~\cite{nanobananapro}, human-filtered. (b) Real captures with a consumer camera.
    }
    \label{fig:transparent_object}
\end{figure}

For transparent-object refinement, we construct both generative and real-world subsets. For the generative subset, we perform human-filtered inconsistency-pair mining. Specifically, we generate paired images intended to depict the same transparent object using FLUX.1-dev~\cite{flux2024} and manually retain pairs that exhibit subject-level inconsistencies. The image with the simpler background is used as \(I_{\text{ref}}\) after lightweight geometric transformations, while the other image is used as \(I_{\text{in}}\). We then refine \(I_{\text{in}}\) with Nano Banana Pro~\cite{nanobananapro} conditioned on \(I_{\text{ref}}\), and manually retain successfully refined results as \(I_{\text{target}}\) (Fig.~\ref{fig:transparent_object}(a)). This construction targets failures that are common for transparent objects, such as incorrect reflection, refraction, and internal structure.

For the real-world subset, we capture transparent objects under controlled conditions (Fig.~\ref{fig:transparent_object}(b)), physically swapping the foreground subject while keeping the scene fixed to form target-degraded pairs. These real captures expose the refiner to optical effects that are difficult to simulate.

\begin{figure}[h]
    \captionsetup{skip=4pt} \includegraphics[width=\linewidth]{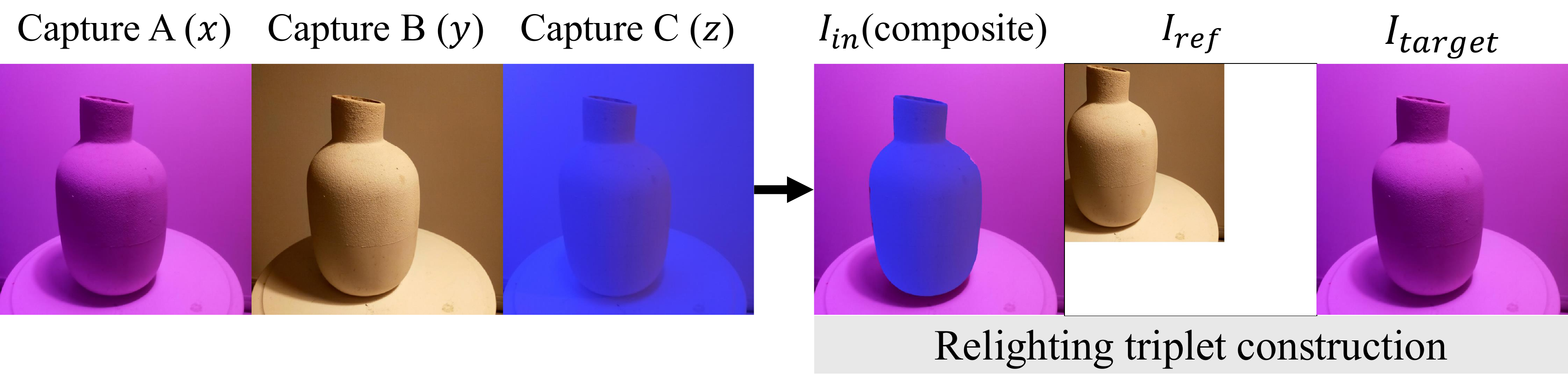}
    \caption{\textbf{Cross-illumination swap-and-composite triplet construction.} 
    From three aligned captures A, B, C under lighting conditions $(x,y,z)$, respectively, we composite C's foreground into A to form \(I_{\text{in}}\), set \(I_{\text{ref}}{=}B\) and \(I_{\text{target}}{=}A\).
    }
    \label{fig:s6_relighting_triplet}
\end{figure}

For relighting mismatch, we construct triplets using a cross-illumination swap-and-composite strategy (Fig.~\ref{fig:s6_relighting_triplet}). We capture the same subject and scene under \(12\sim16\) different illumination conditions. Given three aligned captures of the same setup, denoted as A, B, and C, we synthesize \(I_{\text{in}}\) by replacing the foreground subject in A with the corresponding foreground subject from C using a foreground mask. This creates an input image whose foreground subject follows the illumination of C while the surrounding scene remains from A, introducing a foreground--scene illumination mismatch. We use capture B, after lightweight geometric transformations, as  \(I_{\text{ref}}\), and set capture A as  \(I_{\text{target}}\). This subset teaches the refiner to adapt subject appearance toward the target illumination while avoiding unnecessary changes to the background.

\subsection{Training}
\label{sec:training}
\noindent\textbf{Model architecture.} 
Since our contribution is data-centric, we deliberately adopt an existing conditioning backbone as the experimental vehicle rather than designing a new architecture. We instantiate the refiner with OminiControl~\cite{tan2025} on a frozen FLUX.1-dev~\cite{flux2024} backbone. OminiControl discovers relationships between tokens through the attention mechanism by directly concatenating condition tokens with noisy image tokens into a unified sequence, which makes it a suitable realization for our setting: the conditions are the input image and a reference image of the same subject, with no geometric alignment assumed between them. This lets us attribute any change in correction behavior to the domain-specific triplet supervision rather than to model design.

Following OminiControl, we fine-tune LoRA~\cite{HuSWALWWC22} parameters for the attention layers of FLUX.1-dev while keeping the backbone weights frozen. Training follows the backbone's native objective. We do not introduce task-specific reconstruction, perceptual, identity, or mask-based losses. Instead, the correction and preservation behavior is induced by the domain-specific triplet distribution.

\noindent\textbf{Implementation details.} We set both the LoRA rank and alpha to 128, which yields 463M trainable parameters ($\sim$3.9\% of the 12B frozen backbone) and a 927\,MB LoRA checkpoint (bf16). We use a batch size of 1 and gradient accumulation over 8 steps. Training runs on a single NVIDIA A100 GPU with 80\,GB memory for 195k steps (24.4k optimizer steps), taking 95.1 hours. Experiments are performed at $512\times512$ resolution if not stated otherwise.

\section{Experiments}

\subsection{Evaluation Settings}
\subsubsection{CoCoRefineBench}

To the best of our knowledge, prior post-hoc refinement work~\cite{Jun2026, Ouyang2026} does not provide a publicly available benchmark suited to region-wise quantitative comparison for background-preserving, reference-based subject refinement with paired ground-truth targets. We therefore construct CoCoRefineBench from MS COCO~\cite{lin2014} as a controlled benchmark for region-wise quantitative analysis. Each sample is a triplet \((I_{\text{in}}, I_{\text{ref}}, I_{\text{target}})\), where \(I_{\text{target}}\) is the original image, \(I_{\text{in}}\) is obtained by introducing localized subject degradation via inpainting, and \(I_{\text{ref}}\) is obtained by applying mild geometric transformations to the foreground instance. A successful method should recover the corrupted subject details using the reference image while leaving the uncorrupted background unchanged.

We select target instances that occupy 20\%--90\% of the image and avoid category ambiguity for prompt-based baselines. CoCoRefineBench contains 3,570 triplets, with 2,610/960 samples from the COCO train/val splits, and is fully disjoint from our training data. COCO instance masks are used only for degradation construction and evaluation, and are not provided to our method at inference time.

\subsubsection{TransLightBench-100}
Since CoCoRefineBench provides controlled test cases with synthetically constructed degradations, we further curate a generated subject-failure test set of 103 outputs from subject-driven generation models for a more realistic evaluation. These images focus on challenging cases with various transparent objects under diverse lighting conditions, generated using FLUX.1-Kontext-dev~\cite{flux2024}, Qwen-Image-Edit-2511~\cite{qwenimageedit2511}, and OmniGen2~\cite{Wu2026}. Each sample contains an initial generated image $I_{\text{in}}$ with subject-level inconsistency and a reference image $I_{\text{ref}}$ of the intended subject. To obtain a target for quantitative evaluation, we refine $I_{\text{in}}$ with recent proprietary editing pipelines, Nano Banana 2~\cite{nanobanana2_flash_image} and GPT-Image-2~\cite{openai2026gptimage2}, conditioned on $I_{\text{ref}}$, and manually retain only visually convincing results, i.e., those without noticeable background entanglement and with subject appearance naturally adapted to the lighting, as pseudo-targets $I_{\text{target}}$.

Because these pseudo-targets are produced by prompt-guided multimodal pipelines without spatial guidance, they may exhibit foreground or background drift relative to $I_{\text{in}}$, so we do not treat them as pixel-aligned ground truth. 

\subsection{Experimental Setup}
At inference time, the refiner takes only $I_{\text{in}}$ and $I_{\text{ref}}$ as input and generates the refined image without access to foreground masks or the upstream generator. For evaluation over both CoCoRefineBench and TransLightBench-100, we use a common fixed random seed for each benchmark across models whenever possible. For all baselines that do not require spatial guidance, we use a task prompt asking the model to only correct the target subject in \(I_{\text{in}}\) according to \(I_{\text{ref}}\), while preserving the background, layout, and pose of \(I_{\text{in}}\). Full prompts and additional implementation details are provided in the supplementary material.

\subsection{Evaluation Metrics and Baselines}
\noindent\textbf{Background preservation.} For both CoCoRefineBench and TransLightBench-100, we report \textbf{BG-L1}, computed between $I_{\text{out}}$ and $I_{\text{in}}$ over the background region, to measure unwanted background drift.

\noindent\textbf{Foreground correction.}
The evaluation depends on the type of target available in each test set. On CoCoRefineBench, where pixel-aligned ground-truth targets are available, we report \textbf{FG-L1}, computed between $I_{\text{out}}$ and $I_{\text{target}}$ over the foreground region, along with global image quality metrics, namely MSE, PSNR, SSIM, LPIPS, FID, and CLIP similarity. Among these, FG-L1 and BG-L1 are the primary metrics, as they most directly reflect the objective of background-preserving subject refinement.

On TransLightBench-100, the pseudo-targets may contain drift in both foreground and background regions, and therefore do not support either pixel-aligned foreground comparison or reliable whole-image comparison. We therefore crop the subject region from both $I_{\text{out}}$ and the human-filtered pseudo-target using foreground subject bounding boxes, and compute DINOv2~\cite{oquab2024dinov2} similarity and DreamSim~\cite{fu2023dreamsim} distance between the cropped regions.

\noindent\textbf{Baselines.}
We compare against two groups of publicly available baselines. The \emph{spatial-guidance} group requires specification of the target/reference region at inference. It includes ImageCritic~\cite{Ouyang2026}, a closely related post-hoc refiner, which is given the target region in $I_{\text{in}}$ and the reference region in $I_{\text{ref}}$. It also includes the reference-guided editing/compositing methods AnyDoor~\cite{Chen_2024_CVPR}, MimicBrush~\cite{chen2024zeroshot}, and InsertAnything~\cite{song2026}. The \emph{mask-free} group consists of FLUX.1-Kontext-dev~\cite{flux2024}, fed with a horizontal concatenation of $I_{\text{in}}$ and $I_{\text{ref}}$, and Qwen-Image-Edit-2511~\cite{qwenimageedit2511}, fed with $(I_{\text{in}}, I_{\text{ref}})$ and the refinement prompt. We add a No-edit control returning $I_{\text{in}}$ unchanged, since BG-L1 may favor methods that avoid editing.

\subsection{Quantitative Results}

\begin{table*}[t]
  \centering
  \captionsetup{skip=2pt}
  \footnotesize
  \caption{Quantitative comparison on CoCoRefineBench and TransLightBench-100. ``Guidance'' indicates what a method requires at inference time: \emph{Spatial} (a target/reference region must be specified), \emph{Prompt} (a text instruction drives the edit), or \emph{None} (no additional spatial or prompt guidance). On TransLightBench-100, FG-DINO and FG-DreamSim are computed on the cropped subject region. 
  }
  \label{tab:quant_comparison}
  \setlength{\tabcolsep}{3pt}
\begin{tabular}{ll cccccccc | ccc}
\toprule
& & \multicolumn{8}{c|}{CoCoRefineBench} & \multicolumn{3}{c}{TransLightBench-100} \\
\cmidrule(lr){3-10} \cmidrule(lr){11-13}
Guidance & Method & FG-L1 $\downarrow$ & BG-L1 $\downarrow$ & MSE $\downarrow$ & PSNR $\uparrow$ & SSIM $\uparrow$ & LPIPS $\downarrow$ & FID $\downarrow$ & CLIP $\uparrow$ & FG-DINO $\uparrow$ & FG-DreamSim $\downarrow$ & BG-L1 $\downarrow$ \\
\midrule
\multirow{4}{*}{Spatial}
& AnyDoor~\cite{Chen_2024_CVPR} & 0.2172 & 0.0935 & 0.0630 & 12.86 & 0.40 & 0.5075 & 18.12 & 0.81 & 0.8023 & 0.3000 & 0.0284 \\
& MimicBrush~\cite{chen2024zeroshot} & \underline{0.0583} & \textbf{0.0015} & 0.0060 & \underline{23.69} & \underline{0.76} & \underline{0.1212} & 7.35 & 0.94 & 0.8539 & 0.2567 & \textbf{0.0004} \\
& InsertAnything~\cite{song2026} & 0.1213 & 0.0139 & 0.0176 & 19.01 & 0.62 & 0.2271 & 8.39 & 0.94 & \underline{0.8665} & \textbf{0.1794} & 0.0073 \\
& ImageCritic~\cite{Ouyang2026} & 0.0610 & \underline{0.0061} & \underline{0.0057} & 23.41 & 0.76 & \textbf{0.1165} & \underline{7.28} & \underline{0.95} & 0.8616 & 0.2061 & \underline{0.0025} \\
\midrule
\multirow{2}{*}{Prompt}
& Kontext$^{\dagger}$~\cite{flux2024} & 0.1766 & 0.1267 & 0.0554 & 13.41 & 0.23 & 0.4957 & 23.68 & 0.88 & 0.8263 & 0.2575 & 0.1120 \\
& Qwen-Edit$^{\ddagger}$~\cite{qwenimageedit2511} & 0.1247 & 0.1087 & 0.0323 & 16.96 & 0.60 & 0.3001 & 15.24 & 0.89 & 0.6979 & 0.3382 & 0.1492 \\
\midrule
\multirow{2}{*}{None}
& \textbf{Ours} & \textbf{0.0405} & 0.0261 & \textbf{0.0033} & \textbf{26.15} & \textbf{0.79} & 0.1357 & \textbf{6.35} & \textbf{0.96} & \textbf{0.8742} & \underline{0.1918} & 0.0255 \\
& No-edit$^{*}$ & 0.0676 & 0.0000 & 0.0077 & 22.11 & 0.75 & 0.1386 & 9.24 & 0.93 & 0.8581 & 0.2061 & 0.0000 \\
\bottomrule
\end{tabular}
\vspace{-4pt}
\begin{flushleft}
{\footnotesize $^{\dagger}$FLUX.1-Kontext-dev~\cite{flux2024}. $^{\ddagger}$Qwen-Image-Edit-2511~\cite{qwenimageedit2511}. $^{*}$No-edit returns $I_{\text{in}}$ unchanged, serving as a no-operation control.}
\end{flushleft}
\end{table*}

\noindent\textbf{Results on CoCoRefineBench.}
The two baseline groups expose a trade-off (Table~\ref{tab:quant_comparison}, left): spatial-guidance methods preserve the background well but mostly leave large foreground error, while prompt-driven editors correct aggressively but drift heavily (BG-L1 above 0.10). Our method attains the best FG-L1 (0.0405) among all methods and the best MSE, PSNR, SSIM, FID, and CLIP, while keeping BG-L1 (0.0261) within the same order as mask-restricted methods---all without any additional inference-time guidance. LPIPS slightly favors conservative editors (cf.\ the No-edit control), so we treat FG-L1 and BG-L1 as primary. The No-edit control has zero background drift by construction, yet its much worse FG-L1 confirms our gains come from genuine correction.

\noindent\textbf{Results on TransLightBench-100.}
On real upstream-generator failures (Table~\ref{tab:quant_comparison}, right), the trend holds: prompt-driven editors drift above 0.11, substantially higher than ours (0.0255), while against the spatial-guidance group we attain the best FG-DINO and competitive FG-DreamSim with no region annotation. 

\noindent\textbf{Computational cost.} Inference takes 13.1\,s per image at $512\times512$ resolution (28 sampling steps) on a single A100 GPU (0.076\,images/s), with a peak memory of 32.9\,GiB.

\subsection{Ablation Study}
This ablation is the most direct test of our central claim: because the architecture, losses, and inference procedure are held fixed, any change in behavior must come from the training data. We study the effect of two domain-specific training subsets: transparent-object data and relighting data. Table~\ref{tab:ablation_translit} reports ablation results on TransLightBench-100. 
Removing either subset degrades performance on transparent objects under diverse lighting. The effect is clearest on the foreground metrics: FG-DreamSim worsens from 0.1918 to 0.2421 without transparent-object data and to 0.2184 without relighting data, with FG-DINO and BG-L1 degrading correspondingly. These results support our data-centric framing: the same refiner architecture exhibits different correction behavior depending on the domain-specific triplet distribution used for training.

\begin{figure}[htb] \centering
  \captionsetup{skip=4pt} \begin{subfigure}{1.0\linewidth}
    \centering
    \includegraphics[width=\linewidth]{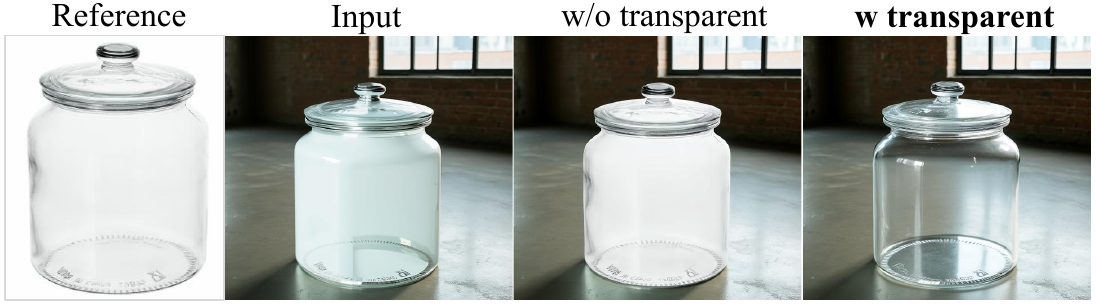}
    \caption{A refinement example with and without the transparent-object subset.}
    \label{fig:ablation-trans}
  \end{subfigure}
  
  \vspace{0.8em}
  
  \begin{subfigure}{1.0\linewidth}
    \centering
    \includegraphics[width=\linewidth]{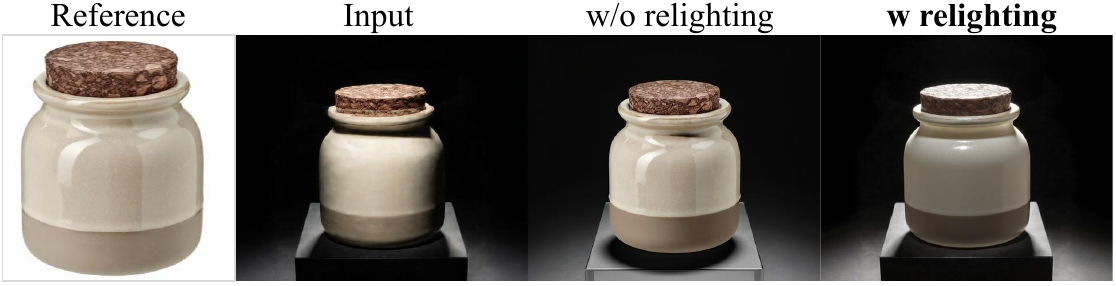}
    \caption{A refinement example with and without the relighting subset.}
    \label{fig:ablation-light}
  \end{subfigure} 

  \caption{Qualitative effect of domain-specific training subsets.
  (a) Removing transparent-object data leads to incorrect transfer of background-entanglement cues.
  (b) Removing relighting data reduces robustness under illumination mismatch. }
  \label{fig:ablation}
\end{figure}

Figure~\ref{fig:ablation} shows the effect qualitatively. Without transparent-object data the model transfers scene-dependent refraction or background cues into the subject, yielding incorrect material appearance; without relighting data it is less robust to reference–input illumination mismatch, leading to less natural integration. Domain-specific subsets thus help the refiner handle failure modes that are hard to learn from generic object supervision alone.

\begin{table}[t]
  \centering
  \captionsetup{skip=4pt} \footnotesize
  \setlength{\tabcolsep}{2.5pt}
  \caption{\textbf{Ablation study on TransLightBench-100.} We remove the transparent-object or relighting subset while keeping the architecture, losses, and inference procedure fixed. Removing either subset degrades both foreground correction (FG-DINO, FG-DreamSim) and background preservation (BG-L1).}
  \label{tab:ablation_translit}
  \begin{tabular}{@{}lccc@{}}
    \toprule
    Variant & FG-DINO $\uparrow$ & FG-DreamSim $\downarrow$ & BG-L1 $\downarrow$ \\
    \midrule
    w/o transparent-object & 0.8631 & 0.2421 & 0.0649 \\
    w/o relighting  & \underline{0.8695} & \underline{0.2184} & \underline{0.0473} \\
  \midrule
    Full model (Ours)            & \textbf{0.8742} & \textbf{0.1918} & \textbf{0.0255} \\
    \bottomrule
  \end{tabular}
\end{table}

\subsection{Results on Real Upstream-Generator Failures}
\label{sec:real_failures}

\begin{figure*}[tb]
  \centering
  \captionsetup{skip=3pt} \includegraphics[width=1.0\linewidth]{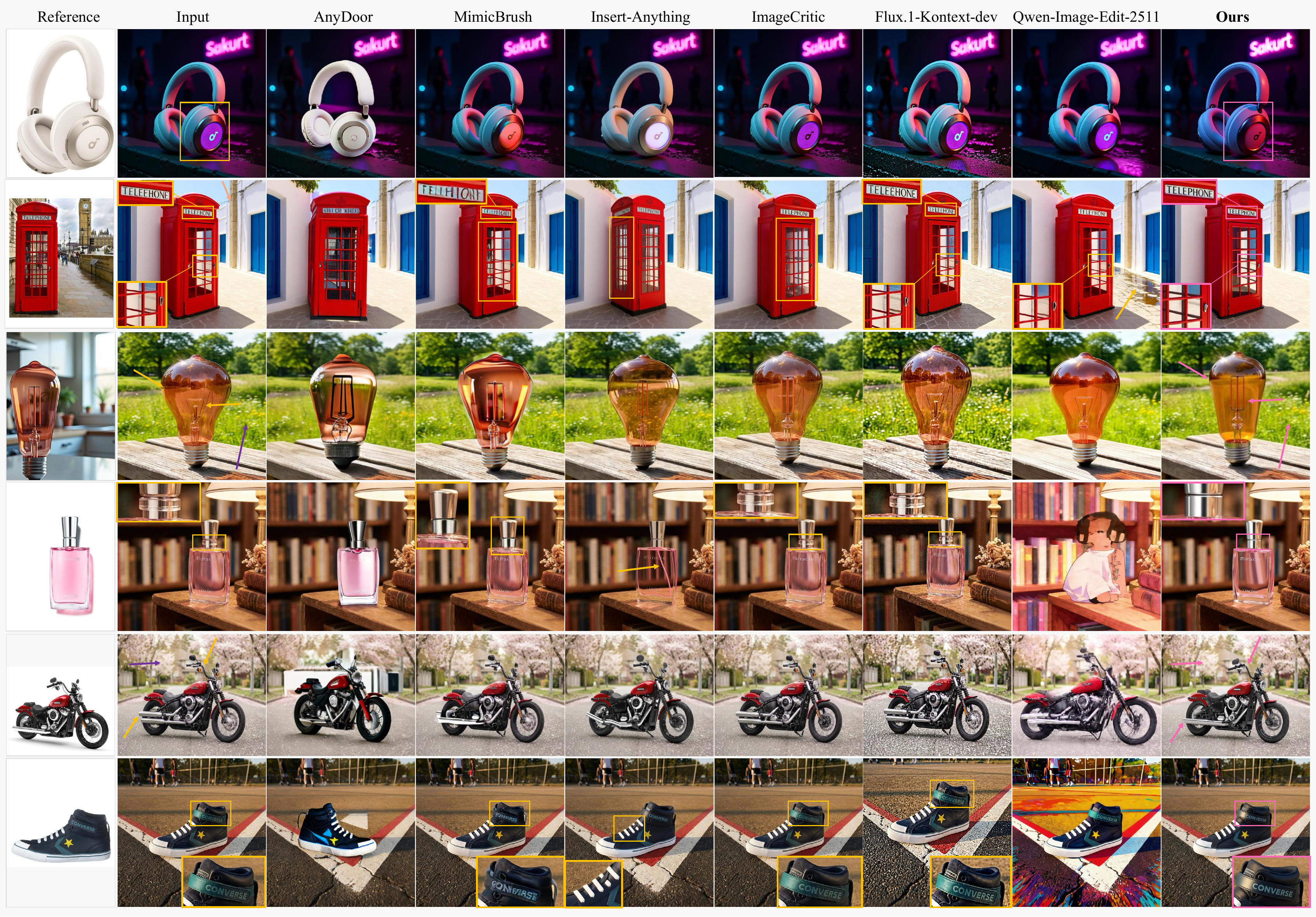}
  \caption{Qualitative comparison against state-of-the-art baselines. Inputs are generated by FLUX.1-Kontext-dev, OmniGen2, Qwen-Image-Edit-2511, and Nano Banana Pro (last three rows). To enable visual synthesis with richer details, we perform inference at $1024\times1024$ resolution. \keeppink{Pink arrows and boxes} indicate regions where the object is correctly restored or the background is properly preserved, while \keeporange{orange arrows and boxes} denote incorrectly generated structures. \keeppurple{Purple arrows} point to areas in the input images where background drift occurs frequently in baseline refinements. }
  \label{fig:quali}
\end{figure*}

We provide qualitative results of our refiner on real outputs generated by upstream image generators and editors. As illustrated in Fig.~\ref{fig:quali}, AnyDoor and MimicBrush tend to introduce visible artifacts within the edited region and fail to integrate the subject naturally into the original scene. Other recent baselines, including both spatially guided and mask-free methods, still struggle to recover critical fine-grained subject details. 
Representative failures across baselines include lighting-dependent appearance inconsistency, logo distortion, incorrect transparent-object structure (glass envelope, filament), and color/structure mismatches, along with undesired layout (FLUX.1-Kontext-dev) and style (Qwen-Image-Edit-2511) changes. Relevant regions are annotated in each row of Fig.~\ref{fig:quali}.

In contrast, our method more accurately restores subject structure, texture, and appearance consistency while preserving the original background content and scene composition. These examples suggest that our method is well suited to the proposed refinement setting, where the goal is to correct localized subject errors without introducing unnecessary non-subject changes.

\section{Failure Cases and Limitations}
\begin{figure}[hbt]
  \centering
  \captionsetup{skip=3pt} \setlength{\tabcolsep}{0pt}

  \begin{tabular}{ccc}
    \scriptsize Reference & \scriptsize Input & \scriptsize Refined \\[2pt]
    \fcolorbox{myborder}{white}{\includegraphics[width=0.14\textwidth]{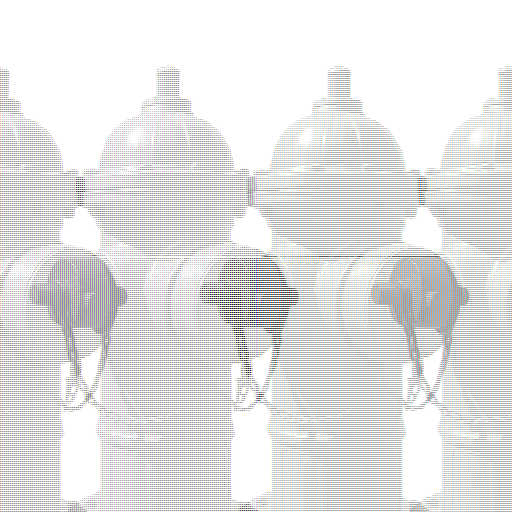}} &
    \includegraphics[width=0.14\textwidth]{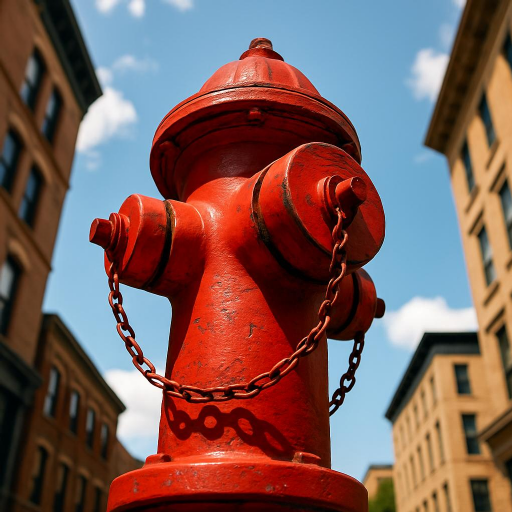} &
    \includegraphics[width=0.14\textwidth]{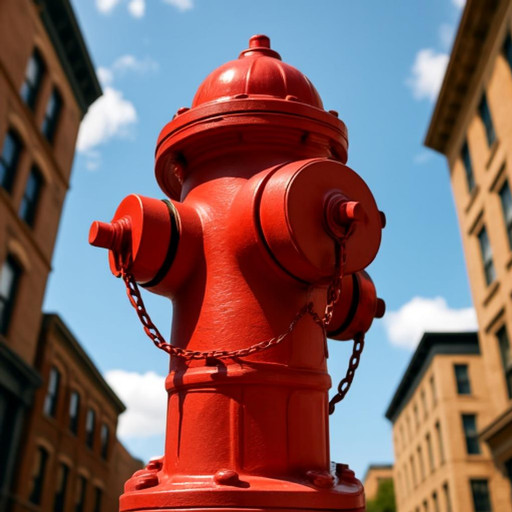} \\
  \end{tabular}

  \caption{Failure case under an extreme viewpoint gap between the reference and input images.}
  \label{fig:discussion}
\end{figure}

While our method can restore subject details when the reference and input exhibit a moderate viewpoint gap (Fig.~\ref{fig:quali}, row 2), performance degrades when the viewpoint gap becomes extreme. In such cases, the visible reference cues may not correspond well to the target view, making it difficult to infer the correct subject appearance (Fig.~\ref{fig:discussion}). 

Our evaluation also has limits. CoCoRefineBench uses synthetic degradations, and TransLightBench-100 relies on human-filtered pseudo-targets rather than true ground truth, so its scores reflect qualitative trends rather than absolute rankings. We mitigate this by anchoring primary claims to CoCoRefineBench, where pixel-aligned targets are available, and report results against closed-source pipelines in the supplementary material.

\section{Conclusion}
\label{sec:conclusion}
We studied \emph{background-preserving, reference-based subject refinement} as a last-mile correction problem for generated images. We proposed a domain-specific triplet construction paradigm that organizes heterogeneous sources into $(I_{\text{in}}, I_{\text{ref}}, I_{\text{target}})$ supervision, expressed as an explicit completion rule keyed to the components each source provides, enabling a lightweight post-hoc refiner to learn subject correction while preserving accepted scene content. Using an existing OminiControl/FLUX.1-dev backbone with LoRA adaptation and no inference-time guidance, our refiner achieves the best foreground correction while maintaining background stability comparable to mask-restricted methods on both controlled test cases and real upstream-generator failures. Future work includes scaling to broader domains and improving robustness under extreme viewpoint gaps.

\clearpage

{
    \small
    \bibliography{main}
}

\end{document}


\maketitle

\section{Inpainting-based local degradation}
\label{sec:supp_d1}
We generate inpainting masks that cover targeted sub-regions of each foreground object and inpaint the masked regions using FLUX.1-Fill-dev~\cite{flux2024} to obtain $I_{\text{in}}$ with localized appearance changes while preserving global content. The mask generation process consists of four stages: detail analysis, center selection, ellipse construction, and masking. Unless stated otherwise, foreground masks are extracted using \emph{BiRef}~\cite{zheng2024}.

\paragraph{Detail Analysis.}
Given an input image and its corresponding binary foreground mask, we compute a per-pixel detail score map to identify visually complex regions suitable for refinement. All computations are performed on a single-channel grayscale image with intensity range $[0,255]$ and no pre-smoothing, at the image's native resolution. We combine three complementary signals:
\begin{itemize}
    \item \textbf{Edges.} A binary edge map formed by the union of Canny edge detection (with hysteresis thresholds of 50 and 150 on the internally-smoothed gradient magnitude), Sobel gradient magnitude thresholded at 30, and absolute Laplacian response thresholded at 20 (Sobel/Laplacian computed on unnormalized magnitudes from raw intensities).
    \item \textbf{Texture.} A multi-scale texture map obtained by computing the local standard deviation within $k\times k$ neighborhoods with $k\in\{3,5,7\}$, accumulated with weights $w_k \propto 1/k$ (normalized to sum to 1), and normalized to $[0,1]$ over foreground pixels.
    \item \textbf{High-frequency.} A high-frequency content map obtained by applying a 2D FFT, zeroing all frequency components within a fixed radius of 30 pixels around the DC component (zero-frequency center), inverse-transforming back to the spatial domain, and normalizing the magnitude to $[0,1]$ over the foreground.
\end{itemize}
The final detail score is computed as a weighted sum with edge/texture/high-frequency weights 0.8/0.6/0.4, normalized to $[0,1]$.

\paragraph{Center Selection.}
Foreground pixels whose detail score exceeds a sensitivity threshold of $0.2$ are designated as candidate locations (with a fallback to $0.1$ if fewer than 50 pixels qualify). We select $K{=}2$ mask center positions by sampling from the candidate set with probability proportional to the continuous detail score. To encourage spatial diversity, we enforce a minimum Euclidean separation between centers, computed as the square root of a target per-mask area (derived from a nominal coverage fraction of $0.12$ applied to the total candidate area). Up to 50 rejection-sampling attempts are made per center. If no sufficiently separated point is found, an unconstrained weighted sample is used.

\paragraph{Ellipse Construction.}
The foreground mask is decomposed into connected components. For each selected center, we identify the connected component it belongs to and compute an equivalent circular radius $r_c=\sqrt{A_c/\pi}$, where $A_c$ is the component area in pixels. The ellipse base radius is set to $r_c \cdot \alpha$ with $\alpha{=}0.5$. To accommodate large components, this radius may exceed the default maximum of 100 pixels, but is capped at $0.8\,r_c$ to prevent covering the majority of a component; a hard minimum of 30 pixels is enforced. The ellipse aspect ratio is derived from the component bounding box dimensions and clamped to $[0.7,1.4]$. The semi-axes are computed by scaling the base radius by $\sqrt{a}$ and $1/\sqrt{a}$, respectively, where $a$ denotes the aspect ratio. Ellipses are axis-aligned and centered at the selected positions.

\paragraph{Masking.}
The rendered ellipses are intersected with the foreground mask (binarized at threshold 127) to remove portions extending beyond the object boundary. The resulting mask is binarized to produce the final binary inpainting mask.

\section{Reference Creation Details}
When building triplets from a single target image, we construct the reference image from $I_{\text{target}}$ using the following procedure.

\subsection{Geometric transformations}
\label{sec:supp_r1}

To improve robustness to spatial misalignment between the reference and target, we generate reference images by applying a chain of randomized geometric transformations to the foreground subject. Instead of presenting the model with a pixel-aligned copy of the target subject, the transformed reference depicts the same subject under a different spatial configuration. This encourages the model to rely on identity-preserving cues (shape, texture, structure) rather than memorizing exact pixel locations.

\paragraph{Augmentation pipeline.}
Each reference image is produced by applying a fixed sequence of geometric transformations. The pipeline consists of four shared transforms (flip, scaling, rotation, and translation), followed by one optional distortion (perspective warp or affine shear). The transforms are applied sequentially, and the final distortion type is selected uniformly at random between two alternatives, as summarized in Table~\ref{tab:augmentation_policy}.

\begin{table*}[htb]
\centering
\scriptsize
\caption{Geometric augmentation pipeline for reference image generation. Transforms are applied sequentially from top to bottom; the final distortion is selected from two alternatives.}
\label{tab:augmentation_policy}
\resizebox{0.85\linewidth}{!}{\begin{tabular}{lccc}
\toprule
\textbf{Transform} & \textbf{Prob.} & \textbf{Parameters} & \textbf{Description} \\
\midrule
Weighted flip       & 1.0 & ---                                              & Horizontal (30\%), vertical (10\%), identity (60\%) \\
Adaptive scaling    & 1.0 & see text                                         & Scale factor conditioned on foreground area ratio \\
Rotation            & 1.0 & $\theta \sim \mathcal{U}(-10^{\circ}, 10^{\circ})$ & Rotation about image center \\
Corner-weighted translation & 1.0 & see text                                  & Translation biased toward image corners \\
\midrule
\multicolumn{4}{l}{\textit{Distortion option A:}} \\
Perspective warp    & 0.5 & intensity $= 0.15$                               & Random four-point perspective distortion \\
\midrule
\multicolumn{4}{l}{\textit{Distortion option B:}} \\
Random shear        & 0.5 & $s_x, s_y \sim \mathcal{U}(-0.1, 0.1)$          & Affine shear along both axes \\
\bottomrule
\end{tabular}}
\end{table*}

\paragraph{Adaptive scaling.}
The scale factor is conditioned on the foreground coverage ratio
\[
r = \frac{\sum_{p} M(p)}{HW}.
\]
where $M$ denotes the binary foreground mask. When the subject is small ($r<0.1$), we zoom in with $s\sim\mathcal{U}(1.1,1.3)$; when large ($r>0.3$), we zoom out with $s\sim\mathcal{U}(0.7,0.9)$; otherwise we apply mild jitter with $s\sim\mathcal{U}(0.9,1.1)$. This prevents the subject from becoming too small to be informative or too large to fit within the frame.

\paragraph{Corner-weighted translation.}
To expose the model to partially occluded or off-center subjects, translations are biased toward image corners. With probability $0.7$, the translation offsets $(t_x,t_y)$ share sign (both directed toward the same corner) and their magnitudes are sampled from the upper portion of the allowed range. With probability $0.3$, offsets are drawn uniformly from the full range without directional bias. The translation magnitude is adaptive: $[0.05,0.15]$ when $r>0.3$ (large subjects, conservative shift) and $[0.10,0.20]$ when $r\leq0.3$ (small subjects, larger shift).

\paragraph{Implementation details.}
All transformations are applied after positioning the foreground subject onto a white background. The same transformations are applied jointly to the RGB image and its binary mask to maintain spatial consistency.

\section{Experimental Setup}
At inference time, our refiner takes only $I_{\text{in}}$ and $I_{\text{ref}}$ as input and generates the refined image without access to foreground masks or the upstream generator. For prompt-guided baselines, we use a task prompt asking the model to correct only the target subject in \(I_{\text{in}}\) according to \(I_{\text{ref}}\), while preserving the background, layout, and pose of \(I_{\text{in}}\). 

For evaluation over both CoCoRefineBench and TransLightBench-100, we use a common fixed random seed for each benchmark across models whenever possible. 

\subsection{Baseline Prompting and Inference Settings}
\label{sec:supp_baseline_settings}
In the following prompt templates, \(\{\mathrm{category}\}\) is replaced by the MS COCO category label~\cite{lin2014}, e.g., \emph{cat} or \emph{bus}, for CoCoRefineBench. For TransLightBench-100, we use the literal word \emph{object} as \(\{\mathrm{category}\}\).

\newcommand{\baselineprompt}{``The input image and the reference image are supposed to depict the same \{category\}, but possibly from different angles, viewpoints, distances, or under different lighting conditions. Please refine the \{category\} in the input image to make it more consistent with the \{category\} in the reference image in terms of fine details, while keeping the layout and the background of the input image as it is. The reference image is provided for reference only.''}
\newcommand{\fluxprompt}{``The left half and the right half of the input image are supposed to depict the same \{category\}, but possibly from different angles, viewpoints, distances, or under different lighting conditions. Please refine the \{category\} in the left half of the image to make it more consistent with the \{category\} in the right half of the image in terms of fine details, while keeping the layout and the background of the left half of the image as it is. Only return the left half of the input image after refinement as the output.''}

\begin{table}[htb]
\centering
\small
\setlength{\tabcolsep}{3pt}
\renewcommand{\arraystretch}{1.15}
\caption{Baseline prompting settings.}
\label{tab:baseline_prompting_settings}

\begin{tabular}{
  >{\centering\arraybackslash}m{2.0cm}
  >{\centering\arraybackslash}m{3.5cm}
  >{\centering\arraybackslash}m{2.0cm}
}
\toprule
Baseline & Input formatting & Prompt template \\
\midrule
Kontext$^{\dagger}$~\cite{flux2024} &
$I_{\text{in}}$ and $I_{\text{ref}}$ concatenated into one image side-by-side. &
P0 \\
\midrule
Qwen-Edit$^{\ddagger}$~\cite{qwenimageedit2511} & \centering $I_{\text{in}}$, $I_{\text{ref}}$ provided separately. &
P1 \\
\bottomrule
\end{tabular}
\vspace{-4pt}
\begin{flushleft}
{\footnotesize $^{\dagger}$FLUX.1-Kontext-dev~\cite{flux2024}. $^{\ddagger}$Qwen-Image-Edit-2511~\cite{qwenimageedit2511}.} 
\end{flushleft}
\end{table}

\paragraph{Prompt P0 (FLUX.1-Kontext-dev).}
\fluxprompt

\paragraph{Prompt P1 (Qwen-Image-Edit-2511).}\label{sec:P1}
\baselineprompt

\subsection{Evaluation Metrics}
\label{sec:metrics}
We evaluate each method on the foreground and the
background separately. For each test
sample we have an input image $I_{\text{in}}$, a reference image
$I_{\text{ref}}$, a refined result $I_{\text{out}}$, and a
target image $I_{\text{target}}$, all converted to RGB and normalized to $[0,1]$. We further use binary foreground masks
$M_{\text{in}}, M_{\text{out}}, M_{\text{target}} \in \{0,1\}^{H\times W}$ for the input, refined, and target images, respectively, obtained by thresholding each mask at $0.5$. All comparisons are made in a common
resolution.

\paragraph{Overlap-based evaluation regions.}
Because a generated object may not be pixel-aligned with the target, we restrict
each comparison to a region on which the two images are meaningfully comparable.
For the \textbf{background} we compare $I_{\text{out}}$ against the
\emph{input} $I_{\text{in}}$ over the intersection of their background regions,
\begin{equation}
  \mathcal{B} =
  (\mathbf{1}-M_{\text{in}})\,\cap\,(\mathbf{1}-M_{\text{out}}),
\end{equation}
i.e.\ pixels that are background in both the input and the generated result. For
the \textbf{foreground} we compare $I_{\text{out}}$ against the
\emph{target} $I_{\text{target}}$ over the intersection of their foreground
regions,
\begin{equation}
  \mathcal{F} = M_{\text{out}}\,\cap\,M_{\text{target}} .
\end{equation}
This overlap formulation avoids penalizing benign differences in object contours.

\paragraph{Pixel-wise fidelity.} On CoCoRefineBench, where pixel-aligned ground-truth targets are available, we compute pixel-wise scores \textbf{FG-L1} and \textbf{BG-L1} as follows. 
\begin{align}
  \mathrm{FG\text{-}L1}
  &= \frac{1}{3|\mathcal{F}|}
  \sum_{p\in\mathcal{F}}
  \left\lVert I_{\text{out}}(p)-I_{\text{target}}(p)\right\rVert_1, \\
  \mathrm{BG\text{-}L1}
  &= \frac{1}{3|\mathcal{B}|}
  \sum_{p\in\mathcal{B}}
  \left\lVert I_{\text{out}}(p)-I_{\text{in}}(p)\right\rVert_1 .
\end{align}
where the sums run over all three color channels and pixels are in $[0,1]$.
Each metric is computed per image over its valid region and then averaged over all pairs. Images with an empty region (i.e.\ $|\Omega|=0$) are excluded.

\paragraph{Foreground similarity.} On TransLightBench-100, the pseudo-targets may contain drift in both foreground and background, and therefore do not support pixel-aligned comparison. We report embedding-based foreground similarities instead to assess perceptual and semantic fidelity of the foreground object. For each pair we crop both
$I_{\text{out}}$ and $I_{\text{target}}$ to the bounding box of the foreground
overlap $\mathcal{F}$, using the \emph{same} rectangle for both images, and
resize each crop to $224\times224$. On the resulting object crops we compute DINO~\cite{oquab2024dinov2} and DreamSim~\cite{fu2023dreamsim} scores. Each score is averaged over all pairs with a non-empty foreground overlap.

\section{Additional Experimental Results}
We additionally perform both quantitative and qualitative comparison against two closed-source multimodal models, Nano Banana 2~\cite{nanobanana2_flash_image} and GPT Image 2~\cite{openai2026gptimage2}. Since both models belong to the prompt-guided category and can take multiple images as input, we use the same prompt template P1 (see Sec.~\ref{sec:P1}) as Qwen-Image-Edit-2511 to perform the refinement task.

\subsection{Quantitative Results}

\paragraph{Results on CoCoRefineBench}
Table~\ref{tab:quant_comparison} compares our refiner with closed-source proprietary multimodal models. On CoCoRefineBench, our method achieves the best results across all reported metrics among the evaluated editing methods, including the lowest FG-L1 and BG-L1. This indicates that it improves subject fidelity while introducing less background drift than other evaluated models. The No-edit control obtains perfect BG-L1 by construction, but performs worse on foreground and global metrics, confirming that preserving the input unchanged is insufficient for the proposed refinement task.

Due to API errors, scores for GPT Image 2 are computed from 3,254 results.

\begin{table*}[ht] \centering
  \captionsetup{skip=2pt}
  \footnotesize
  \caption{Quantitative comparison on CoCoRefineBench and TransLightBench-100. ``Guidance'' indicates what a method requires at inference time: \emph{Prompt} (a text instruction drives the edit), or \emph{None} (no extra guidance). On TransLightBench-100, FG-DINO and FG-DreamSim are computed on the cropped subject region. Nano Banana 2 and GPT Image 2 are shown for reference only and are not directly comparable on TransLightBench-100. They are excluded from the best/second-best highlighting.}
  \label{tab:quant_comparison}
  \setlength{\tabcolsep}{3pt}
\begin{tabular}{ll cccccccc | ccc}
\toprule
& & \multicolumn{8}{c|}{CoCoRefineBench} & \multicolumn{3}{c}{TransLightBench-100} \\
\cmidrule(lr){3-10} \cmidrule(lr){11-13}
Guidance & Method & FG-L1 $\downarrow$ & BG-L1 $\downarrow$ & MSE $\downarrow$ & PSNR $\uparrow$ & SSIM $\uparrow$ & LPIPS $\downarrow$ & FID $\downarrow$ & CLIP $\uparrow$ & FG-DINO $\uparrow$ & FG-DreamSim $\downarrow$ & BG-L1 $\downarrow$ \\
\midrule
\multirow{2}{*}{Prompt}
& Nano Banana 2~\cite{nanobanana2_flash_image} & 0.0762 & 0.0337 & 0.0116 & 21.14 & 0.68 & 0.1732 & 8.69 & 0.94 & \color{lightgray}0.9733  & \color{lightgray}0.0417 & \color{lightgray}0.0138 \\
& GPT Image 2$^{\dagger}$~\cite{openai2026gptimage2} & 0.0969 & 0.0443 & 0.0152 & 19.43 & 0.59 & 0.2092 & 8.79 & 0.94 & \color{lightgray}0.9202 & \color{lightgray}0.1338 & \color{lightgray}0.0170 \\
\midrule
\multirow{2}{*}{None}
& \textbf{Ours} & \textbf{0.0405} & \textbf{0.0261} & \textbf{0.0033} & \textbf{26.15} & \textbf{0.79} & \textbf{0.1357} & \textbf{6.35} & \textbf{0.96} & {0.8742} & {0.1918} & 0.0255 \\
& No-edit$^{*}$ & 0.0676 & 0.0000 & 0.0077 & 22.11 & 0.75 & 0.1386 & 9.24 & 0.93 & 0.8581 & 0.2061 & 0.0000 \\
\bottomrule
\end{tabular}
\vspace{-4pt}
\begin{flushleft}
{\footnotesize $^{\dagger}$ Scores for GPT Image 2 are computed from 3,254 results due to API errors. $^{*}$No-edit returns $I_{\text{in}}$ unchanged, serving as a no-operation control.} 
\end{flushleft}
\end{table*}

\begin{figure*}[ht] \centering
  \captionsetup{skip=2pt} \includegraphics[width=1.0\linewidth]{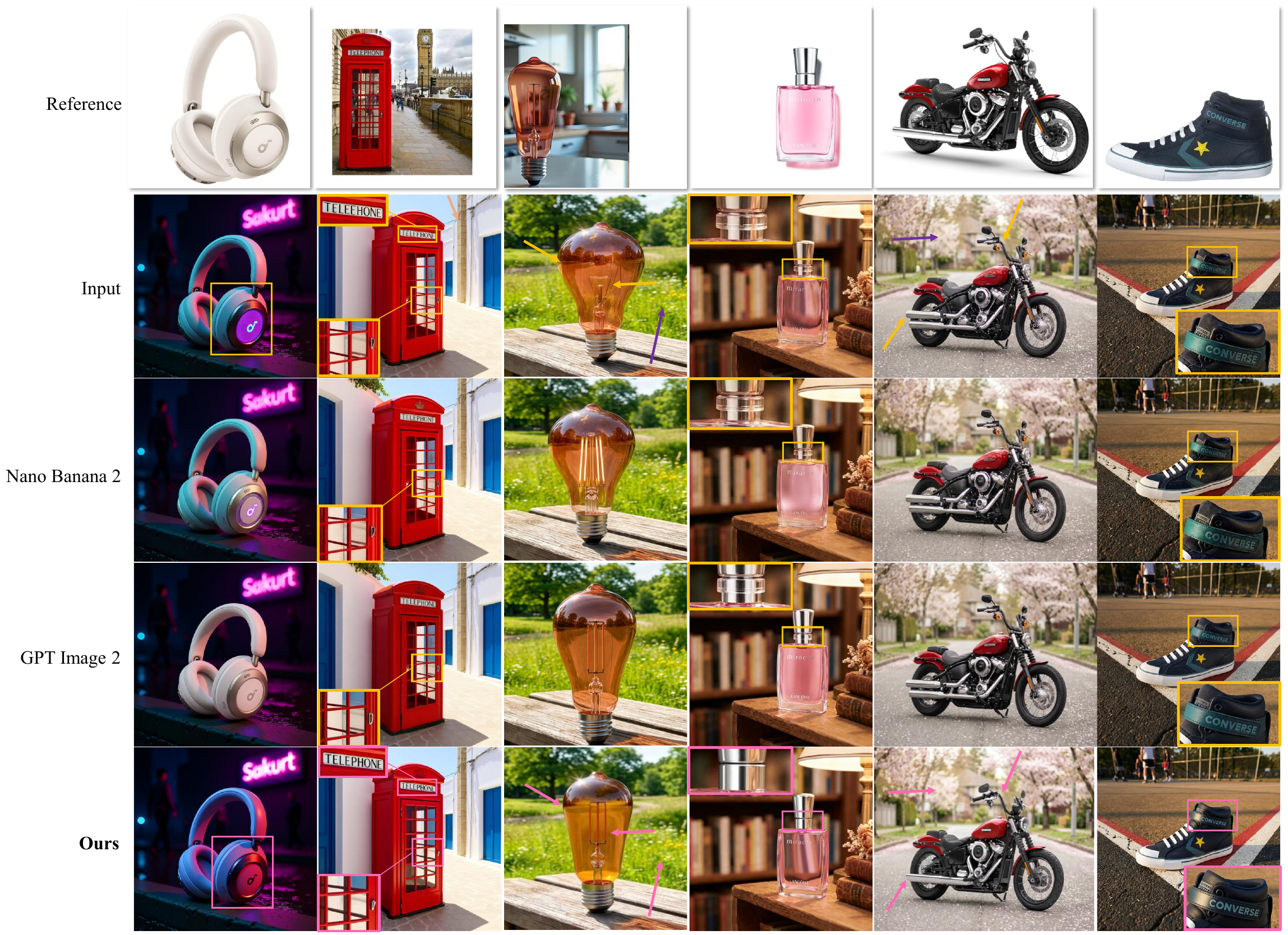}
  \caption{Qualitative comparison against closed-source multimodal models. Inputs are generated by FLUX.1-Kontext-dev, OmniGen2, Qwen-Image-Edit-2511, and Nano Banana Pro~\cite{nanobananapro} (last three columns). To enable visual synthesis with richer details, we perform inference at $1024\times1024$ resolution. \keeppink{Pink arrows and boxes} indicate regions where the object is correctly restored or the background is properly preserved, while \keeporange{orange arrows and boxes} denote incorrectly generated structures. \keeppurple{Purple arrows} point to areas in the input images where background drift occurs frequently in results refined by Nano Banana 2 and GPT Image 2. }
  \label{fig:quali_suppl}
\end{figure*}

\paragraph{Results on TransLightBench-100}
On TransLightBench-100, curated from real upstream-generator failures, Nano Banana 2 and GPT Image 2 are shown only for reference because they are used to construct the pseudo-targets and are therefore not directly comparable. Their high FG-DINO/FG-DreamSim values reflect proximity to the evaluation targets rather than genuine correction quality. 

Compared with the No-edit control, our method improves foreground similarity, increasing FG-DINO from 0.8581 to 0.8742 and reducing FG-DreamSim from 0.2061 to 0.1918, while maintaining moderate background drift. These results show that the refiner performs non-trivial subject correction on real upstream-generator failures, rather than simply preserving the input image unchanged.

Scores on TransLightBench-100 should therefore be read as qualitative trends rather than absolute rankings. We treat CoCoRefineBench, whose targets are pixel-aligned originals, as our primary quantitative evidence, and use TransLightBench-100 as a complementary stress test.

\subsection{Results on Real Upstream-Generator Failures}
\label{sec:real_failures}

To complement Fig.~7 in the main paper, we further provide qualitative comparisons against closed-source models on real outputs generated by upstream image generators and editors. As illustrated in Fig.~\ref{fig:quali_suppl}, these closed-source multimodal models still exhibit failures in correcting fine-grained subject details or integrating the subject into the original scene. Their failure modes include lighting-dependent appearance inconsistency, color/structure mismatches, incorrect transparent-object structure (glass envelope, filament), and undesired layout (GPT Image 2, column 3) changes. 

These examples further highlight the behavior of our refiner under challenging real generated failures. Rather than relying on broad semantic regeneration, our method makes targeted subject-level corrections while keeping the accepted parts of the input image stable.

{
    \small
    \bibliography{suppl}
}